\documentclass{article} 
\usepackage{iclr2024_conference,times}

\usepackage{microtype}
\usepackage{graphicx}
\usepackage{epsfig}
\usepackage{booktabs}
\usepackage{amsmath}
\usepackage{amssymb}
\usepackage{mathtools}
\usepackage{amsthm}
\usepackage{multirow}
\usepackage{subfloat}
\usepackage{subfig}
\usepackage{tabulary}
\usepackage[dvipsnames]{xcolor}
\usepackage{soul}
\usepackage{xspace}
\usepackage{adjustbox}
\usepackage{array}
\usepackage{transparent}
\usepackage{algorithm}
\usepackage{listings}
\usepackage{url}

\usepackage{hyperref}
\hypersetup{urlcolor=teal}
\hypersetup{linkbordercolor=teal,citebordercolor=teal,urlbordercolor=teal}

\usepackage[capitalize,noabbrev]{cleveref}

\newcommand{\bd}[1]{\textbf{#1}}
\newcommand{\app}{\raise.17ex\hbox{$\scriptstyle\sim$}}

\newcolumntype{x}[1]{>{\centering\arraybackslash}p{#1pt}}

\newlength\savewidth

\theoremstyle{plain}

\theoremstyle{definition}

\theoremstyle{remark}

\usepackage[textsize=tiny]{todonotes}

\title{SCAR-Net: Style-agnostic Cinematic Action Recognition and Shot Retrieval via  Augmented Stylization}

\author{José  E. Lorenzo, Juan  F. Quintero, Pedro R. Félix, Enrique D. Gallardo\\
\\University of Guadalajara\\
\texttt{jose.enrico.lorenzo@outlook.com} \\
}

\iclrfinalcopy 

\begin{document}

\maketitle

\begin{abstract}
Understanding full-length movies and retrieving highlighted action shots, requires video recognition models that remain invariant across extreme visual aesthetics ranging from live-action cinematography to various stylistic scenes. Existing spatiotemporal models overfit to domain-specific texture and color statistics, causing severe accuracy drops when evaluated on unseen artistic styles. In this paper, we present a complete, end-to-end style-agnostic cinematic shot understanding and retrieval framework. We first employ TransNet V2 to automatically partition untrimmed movies into atomic temporal shots, and then apply our lightweight action recognition backbone to classify each shot and index its representation for fast retrieval. To achieve true style invariance without sacrificing real-time throughput, we construct CineStyle-4M, a large-scale stylized video classification dataset of 4 million clips synthesized from MovieNet, Kinetics-400 and youtube movie clips across 31 diverse visual styles using TeleStyle V2. Architecturally, we upgrade super efficient Temporal Fully Connected Networks (TFCNet) with an embedded Style-Normalized TFC (SN-TFC) block that removes domain-specific channel statistics prior to global temporal mixing, and train the network with a joint cross-entropy and InfoNCE contrastive loss for style-agnostic action aggregation across cross-style video pairs. Extensive experiments demonstrate that our approach achieves state-of-the-art action recognition and shot retrieval across seen and unseen cinematic mediums while maintaining real-time shot processing with zero generative overhead at inference.
\end{abstract}

\section{Introduction}

Automated movie understanding and shot-level action retrieval—such as locating every shot in a film where a gunshot is fired, a sword fight takes place, or a chase unfolds—are essential for cinema indexing, content moderation, and intelligent video editing \citep{huang2020movienet}. Unlike curated short-clip benchmarks \citep{k400} captured under uniform camera conditions, real-world cinema and animation span an extraordinary spectrum of visual styles. A sword clash in a live-action period film, a 3D animated blockbuster, a 2D cartoon, a stop-motion claymation sequence, or a stylized line-art short shares identical  kinematic motion trajectories yet occupies completely disjoint pixel and texture distributions.

Building a practical movie shot understanding pipeline requires solving two coupled challenges: (1) accurately segmenting untrimmed films into coherent shots and classifying each shot at high speed, and (2) ensuring the action classifier is style-agnostic so it generalizes reliably to unseen visual aesthetics. While 3D convolutional networks \citep{slowfast,zhangv4d,nonlocal,he2016deep,zhang2020knowledge} and video transformers \citep{bertasius2021spacetime,dosovitskiy2020image,vaswani2017attention,bai2025qwen3,clip} incur heavy computational overhead when scanning thousands of shots per movie, Temporal Fully Connected Networks (TFCNets) \citep{zhang2022tfcnet} achieve global video-level temporal receptive fields at a fraction of the parameters and FLOPs by pairing video-level 2+1D CNNs (\textbf{V3D}) with channel-averaged Temporal Fully Connected (TFC) layers.

However, standard TFCNet models suffer from severe appearance sensitivity: because TFC blocks average raw spatial channel activations $\frac{1}{C_{\text{in}}} \sum_{c=1}^{C_{\text{in}}} V_c$ directly before multiplying by global temporal mixing matrices $W^{\text{connected}} \in \mathbb{R}^{C_{\text{out}} \times T \times T}$, changes in artistic medium, lighting, or rendering style directly perturb temporal reasoning. Standard photometric augmentations (color jitter, random grayscale) cannot bridge complex domain gaps such as photorealistic live-action to clay toy, PVC toy, low-poly 3D, or extreme simple line art.

To address both data scarcity and architectural style sensitivity, we introduce SCAR-Net for \bd{S}tyle-agnostic \bd{C}inematic \bd{A}ction \bd{R}ecognition Networks for movie shot understanding in out-of-distribution (OOD) domains:
\begin{enumerate}
    \item \textbf{TransNet V2 + Fast Shot Classification Pipeline:} untrimmed movies are segmented into atomic shots via TransNet V2 \citep{soucek2024transnet}, and each shot is classified and embedded in a single forward pass with efficient TFCNets \cite{zhang2022tfcnet}.
    \item \textbf{CineStyle-4M:} Using the state-of-the-art highly efficient content-preserving style transfer model TeleStyle V2 \citep{telestylev2}, we transform source videos from Kinetics-400 \citep{k400} and key frames from MovieNet \citep{huang2020movienet} and our collected youtube movie clips  across 31 distinct visual styles—including 3D cartoon, 2D cartoon, low poly, oil painting, clay toy, PVC toy, extreme simple line art etc, leading to a near 4M clips training corpus with preserved ground-truth action labels.
    \item \textbf{Style-Normalized TFC Block with InfoNCE Action Aggregation:} We modify the TFC structure by integrating explicit Style Normalization \citep{adaln} directly inside each TFC block before channel-temporal aggregation, and optimize an InfoNCE contrastive loss \citep{infonce} alongside classification cross-entropy to pull same-action videos across all 31 styles into a unified, style-agnostic representation space.
\end{enumerate}

Our SCAR-Net  achieves state-of-the-art performance across cinematic highlight retrieval and Out-of-distribution stylized and lighting action recognition.

\begin{figure}[t]
  \centering
  \includegraphics[width=1\linewidth]{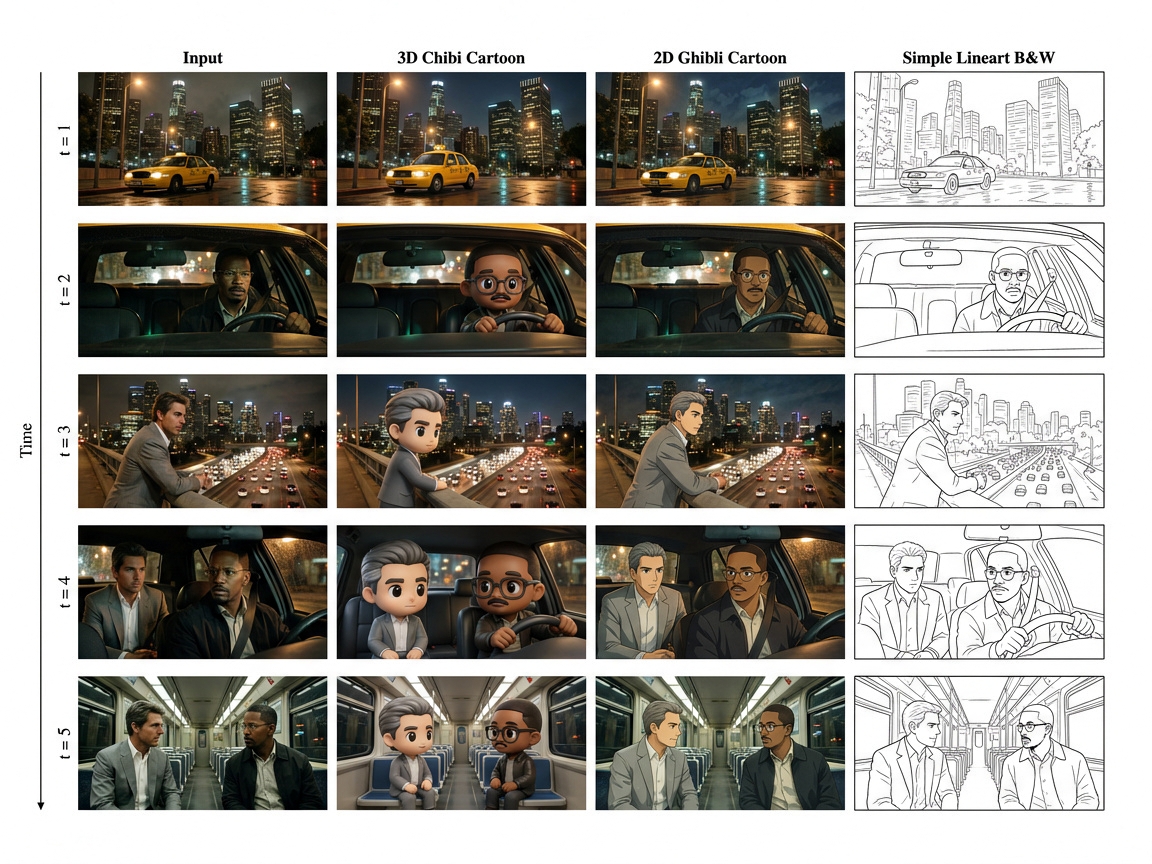}
  \caption{We first segment the long movie into shots via TransNet V2, and then stylize each shot to different styles with TeleStyle V2, obtaining CineStyle-4M dataset. }
  \label{fig:intro}
\end{figure}

\section{Related Work}

{\bf Shot Boundary Detection and Movie Understanding.} Accurate shot segmentation is the prerequisite for film-level analysis. TransNet V2 \citep{soucek2024transnet} provides fast, high-precision shot boundary detection using dilated 3D convolutions and frame-similarity features, making it standard for segmenting full-length movies into atomic shots. Large-scale cinema benchmarks such as MovieNet \citep{huang2020movienet} formulate action recognition and shot retrieval in narrative films, yet existing methods focus predominantly on live-action footage rather than cross-medium generalization.

{\bf Efficient Spatiotemporal Video Recognition.} Spatiotemporal models span two-stream networks \citep{DBLP:conf/nips/SimonyanZ14}, 3D CNNs \citep{nonlocal,slowfast}, 4D convolutional networks (V4D) \citep{huang20204d}, video transformers \citep{bertasius2021spacetime,dosovitskiy2020image,clip}, and video-level sampling architectures \citep{DBLP:conf/eccv/WangXW0LTG16,zhang2022tfcnet}. TFCNet \citep{zhang2022tfcnet} combines Residual Depthwise (RDW) 3D convolutions (V3D) with channel-averaged TFC layers, achieving global temporal reasoning with significantly lower GFLOPs than V4D—an essential property when classifying thousands of shots per feature film.

{\bf Content-Preserving  Stylization and Image Editing.} Diffusion Transformers \citep{dit,flux2024,esser2024scaling} based image customization models \cite{gemini3pro,telestyle,gpt5,tan2024ominicontrol,qwenstyle,flux-2-2025,labs2025flux,styleccl,h3image} have enabled faithful  style transfer beyond Diffusion UNets \citep{ddpm,firstdiffusion,Rombach2021HighResolutionIS,podell2023sdxl} based  image stylization and editing models \cite{imagic,zhang2023forgedit,fastimagic,wang2023styleadapter,zhang2024hyper,styleslot,zhang2024vp} . TeleStyle V1 \citep{telestyle} and TeleStyle V2 \citep{telestylev2} use dual patch embedders (anchoring the style reference at temporal index $0$ while locking frame indices $1 \dots T$) and Distribution Matching Distillation (DMD) \citep{dmd2} to preserve exact motion trajectories across diverse artistic styles. Concurrently, instance normalization \citep{adaln} and InfoNCE contrastive learning \citep{infonce} provide principled mechanisms for stripping style statistics and clustering semantic invariants across augmented views.

\section{Methodology}
\label{sec:method}

\subsection{End-to-End Movie Shot Segmentation and Inference Pipeline}
Given an untrimmed input movie $\mathcal{M}$ of arbitrary duration, we first apply TransNet V2 \citep{soucek2024transnet} to detect sharp cuts and gradual transitions, partitioning $\mathcal{M}$ into a sequence of $N_s$ non-overlapping atomic shots $\{S_1, S_2, \dots, S_{N_s}\}$. For each shot $S_i$, we perform video-level uniform sampling by dividing $S_i$ into $T$ temporal segments and extracting the center frame of each segment to form an input tensor $V_i \in \mathbb{R}^{C \times T \times H \times W}$. Each shot is passed through our trained style-agnostic backbone to produce both discrete action probabilities $\hat{y}_i$ (e.g., gunshot, sword fight, punch, chase) and an L2-normalized embedding $z_i \in \mathbb{S}^{d-1}$ for cross-style shot retrieval. Crucially, no diffusion stylization is executed at test time, enabling real-time processing across full-length movies.

\subsection{CineStyle-4M: a stylized video action recognition dataset}
To eliminate appearance shortcuts during training, we construct CineStyle-4M, a 4-million-clip stylized video classification dataset built from MovieNet \citep{huang2020movienet}, Kinetics-400 \citep{k400} and our private youtube movie clips.

\begin{itemize}
    \item \textbf{Source Video Curation:} We aggregate cinematic action clips from MovieNet alongside diverse human action videos from Kinetics-400, yielding approximately $140,000$ clean source clips covering fine-grained movie interactions (gunshots, sword fights, martial arts, chases, explosions) and general human actions.
    \item \textbf{31-Style Taxonomy:} Using TeleStyle V2 \citep{telestylev2} conditioned on curated style reference images and Qwen2.5-VL-7B enhanced prompts \citep{bai2025qwen2}, we stylize every source clip into 31 distinct visual styles: \emph{3D cartoon, 2D cartoon, low poly, oil painting, clay toy, PVC toy, extreme simple line art, watercolor, ink wash, monochrome noir,  neon, comic halftone, pencil sketch, pastel illustration, ukiyo-e, pixel art, stained glass, paper cutout, voxel art, cyberpunk wireframe, charcoal drawing, gouache, vintage 35mm, impressionism, pop art, chibi anime, bronze sculpture, origami, crayon drawing, cel-shaded game, and futuristic hologram}.
    \item \textbf{Scale and Label Preservation:} Combining original clips with their 31 stylized counterparts produces 4M labeled video clips. Because TeleStyle V2 locks temporal frame indices $1 \dots T$ via DMD-regularized dual patch embedders, actor kinematics and object trajectories remain intact, preserving all ground-truth action labels $y_i$.
\end{itemize}

\subsection{Backbone Architecture and Style-Normalized TFC Block}
We adopt the efficient V3D Depthwise ResNet50 backbone \cite{zhang2022tfcnet}, which interleaves spatial $1 \times 3 \times 3$ convolutions with Residual Depthwise (RDW) $3 \times 1 \times 1$ temporal convolutions:
\begin{equation}
O_j = V_c + W^{\text{depthwise}}_{jc} * V_c, \quad c = j.
\label{eq:rdw}
\end{equation}

Due to the efficient design of TFCNet, the computation cost and parameters are almost identical with 2D ResNet \cite{he2016deep}.

{\bf Style-Normalized TFC (SN-TFC) Structure.} In vanilla TFCNet \citep{zhang2022tfcnet}, a TFC branch averages raw input channels before applying a shared temporal mixing matrix $W^{\text{connected}}_j \in \mathbb{R}^{T \times T}$. When visual styles shift across 31 artistic domains, first- and second-order channel statistics ($\mu, \sigma$) vary dramatically, corrupting the channel-averaged temporal signal.

To structurally decouple temporal mixing from visual style, we upgrade every TFC block into a Style-Normalized TFC (SN-TFC) block. Specifically, given input feature map $V \in \mathbb{R}^{B \times C_{\text{in}} \times T \times H \times W}$, we first apply Style Normalization via channel-wise Instance Normalization over the spatiotemporal feature volume to strip domain-specific color, contrast, and texture statistics while preserving structural layout and transient motion spikes:
\begin{equation}
\widehat{V}_{b,c,t,h,w} = \gamma_c \cdot \frac{V_{b,c,t,h,w} - \mu_{b,c}}{\sqrt{\sigma_{b,c}^2 + \epsilon}} + \beta_c,
\label{eq:sn}
\end{equation}
where $\mu_{b,c}$ and $\sigma_{b,c}^2$ are computed across $(T, H, W)$ for each sample $b$ and channel $c$, and $(\gamma_c, \beta_c)$ are learnable affine parameters. The normalized features are then channel-averaged and projected across time:
\begin{equation}
O_{\text{SN-TFC}} = \cup_j^{C_{\text{out}}} W^{\text{connected}}_j \left( \frac{1}{C_{\text{in}}} \sum_{c=1}^{C_{\text{in}}} \widehat{V}_c \right).
\label{eq:sn_tfc}
\end{equation}
This structural modification adds only $2C_{\text{in}}$ parameters per SN-TFC block while ensuring that global temporal mixing operates strictly on style-scrubbed structural representations.

\subsection{InfoNCE Contrastive Loss for Style-Agnostic Action Aggregation}
While SN-TFC removes low-level style statistics inside intermediate layers, high-level semantic embeddings can still drift across extreme styles (e.g., extreme simple line art vs. 3D cartoon). Following 3D global average pooling of the final representation $h_i \in \mathbb{R}^{2048}$, we attach a linear classification head ($\hat{y}_i$) and a two-layer MLP projection head outputting an L2-normalized embedding $z_i \in \mathbb{S}^{d-1}$ ($d=256$).

During training on CineStyle-4M, each mini-batch samples clean source videos alongside stylized counterparts drawn randomly from the 31 styles. For an anchor video $i$ with action label $y_i$, let $\mathcal{P}(i)$ denote all positive samples in the batch sharing the same action class ($y_p = y_i$, spanning different artistic styles and source clips), and let $\mathcal{A}(i)$ denote all batch samples excluding $i$. We formulate a multi-positive InfoNCE contrastive loss \citep{infonce,moco} for style-agnostic action aggregation:
\begin{equation}
\mathcal{L}_{\text{InfoNCE}} = -\sum_{i \in \mathcal{B}} \frac{1}{|\mathcal{P}(i)|} \sum_{p \in \mathcal{P}(i)} \log \frac{\exp\big(z_i^\top z_p / \tau\big)}{\sum_{a \in \mathcal{A}(i)} \exp\big(z_i^\top z_a / \tau\big)},
\label{eq:infonce}
\end{equation}
where $\tau$ is a temperature scaling parameter. By contrasting same-action clips across diverse styles against different-action clips (including same-style negatives), $\mathcal{L}_{\text{InfoNCE}}$ explicitly aggregates videos by action semantics rather than visual style. The overall training objective combines standard cross-entropy classification loss with InfoNCE action aggregation:
\begin{equation}
\mathcal{L}_{\text{total}} = \mathcal{L}_{\text{CE}}(\hat{y}_i, y_i) + \lambda \mathcal{L}_{\text{InfoNCE}}.
\label{eq:total_loss}
\end{equation}
where we empirically set $\lambda = 0.4$.

\section{Experiments}
\label{sec:exp}

\subsection{Datasets, Benchmarks, and Evaluation Protocol}
We evaluate our framework across three complementary settings:
\begin{itemize}
    \item \textbf{Unseen Real-World Cinematic  and Animated Movies:} Combined by testsets of Kinetics-400 and MovieNet.
    \item \textbf{CineStyle-4M testsets:} containing 31k testing videos with 31 styles except realism.

    \item \textbf{Zero-Shot Unseen Styles:} We contacted the author of H3 Restyle \cite{h3restyle} and PromptRoute \cite{promptroute} to obtain their testing set, which are completely out-of-distribution  for our SCAR-Net, and we use their testing set style references to render our testset videos from CineStyle-4M. Such OOD data are aimed to measure true zero-shot generalization.
\end{itemize}
We report Top-1 / Top-5 Action Accuracy for shot classification, Recall@1 (R@1) and mAP for cross-style shot retrieval using $z_i$, and end-to-end throughput (shots/sec) including TransNet V2 segmentation.

\subsection{Implementation Details}
TransNet V2 runs at $>100\times$ real-time speed to extract shot boundaries from raw movie files. For our backbone, we initialize V3D Depthwise ResNet50 from ImageNet-1k weights \citep{DBLP:conf/cvpr/DengDSLL009} with $T=32$ sampled frames at $224 \times 224$ resolution. We train on CineStyle-4M using SGD (initial LR $0.01$, cosine decay, batch size $128$, InfoNCE temperature $\tau = 0.07$, loss weight $\lambda = 0.5$). At test time, inference runs purely on our trained backbone without TeleStyle V2.

\subsection{Main Results and Comparison with Baselines}
\cref{tab:main_results} compares our model against V4D \citep{zhangv4d}, TimeSformer \citep{bertasius2021spacetime}, and vanilla TFCNet \citep{zhang2022tfcnet}. Our method preserves TFCNet's high efficiency ($132.1$ GFLOPs, $7\times$ lower than V4D) while boosting Top-1 accuracy across the 31 stylized domains by $+33.1\%$ and unseen-style shot retrieval mAP by $+27.2\%$.

\begin{table}[!bht]
\centering
\adjustbox{max width=\textwidth}{
\begin{tabular}{c|c|cc|cc|cc|c}
\hline
\multirow{2}{*}{Model} & \multirow{2}{*}{Training Data} & \multicolumn{2}{c|}{\textbf{Realism Testset}} & \multicolumn{2}{c|}{\textbf{CineStyle-4M Testset}} & \multicolumn{2}{c|}{\textbf{Unseen Styles (Zero-Shot)}} & \multirow{2}{*}{GFLOPs} \\
 & & Top-1 & mAP & Top-1 & mAP & Top-1 & mAP & \\
\hline
V4D \citep{zhangv4d} & Clean Only & 75.8 & 67.4 & 33.2 & 28.9 & 29.4 & 25.1 & 934.0 \\
TimeSformer \citep{bertasius2021spacetime} & Clean Only & 77.6 & 69.8 & 38.5 & 33.4 & 34.1 & 29.8 & 590.0 \\
Vanilla TFCNet \citep{zhang2022tfcnet} & Clean Only & 80.4 & 73.1 & 36.8 & 31.7 & 32.0 & 27.6 & 132.0 \\
Vanilla TFCNet & CineStyle-4M & 81.9 & 74.8 & 64.2 & 56.5 & 55.3 & 48.2 & 132.0 \\
\hline
\textbf{SCAR-Net} & CineStyle-4M & \bd{83.8} & \bd{78.2} & \bd{69.9} & \bd{63.1} & \bd{61.7} & \bd{54.8} & \bd{132.0} \\
\hline
\end{tabular}
}
\caption{Action classification (Top-1 \%) and cross-style shot retrieval (mAP \%) across Realism testset, CineStyle-4M testset, and Unseen OOD testset.}
\label{tab:main_results}
\end{table}

\subsection{Ablation Studies}
\cref{tab:ablation} isolates the contributions of our 4M-scale 31-style dataset, the Style-Normalized TFC (SN-TFC) structure, and the InfoNCE contrastive action aggregation loss:
\begin{itemize}
    \item \textbf{Impact of CineStyle-4M (31 Styles):} Scaling stylized training data from clean clips to 4M clips across 31 styles yields the largest foundational gain ($+27.4\%$ Top-1 on 31 styles).
    \item \textbf{Impact of SN-TFC Structure:} Embedding Style Normalization inside TFC blocks improves unseen zero-shot style accuracy by $+3.8\%$ over vanilla TFCNet trained on the exact same 4M dataset, confirming that removing channel statistics prior to temporal mixing prevents style leakage.
    \item \textbf{Impact of InfoNCE Action Aggregation:} Adding $\mathcal{L}_{\text{InfoNCE}}$ further improves cross-style retrieval mAP by $+4.1\%$ and unseen Top-1 accuracy by $+2.6\%$ by tightly clustering identical actions across extreme visual mediums (such as line art and claymation).
\end{itemize}

\begin{table}[t]
\centering
\adjustbox{max width=\textwidth}{
\begin{tabular}{l|c|c|c}
\hline
Configuration & Realism Top-1 & CineStyle Top-1 & Unseen Style mAP \\
\hline
Vanilla TFCNet (Clean Data Only) & 80.4 & 36.8 & 27.6 \\
+ CineStyle-4M (31 Styles, $\mathcal{L}_{\text{CE}}$ only) & 81.9 & 64.2 & 48.2 \\
+ Style-Normalized TFC (SN-TFC) Structure & 82.9 & 67.6 & 50.7 \\
+ InfoNCE Contrastive Action Aggregation (\textbf{Full}) & \bd{83.8} & \bd{69.9} & \bd{54.8} \\
\hline
\end{tabular}
}
\caption{Ablation study isolating the 4M 31-style dataset, SN-TFC block modification, and InfoNCE contrastive loss.}
\label{tab:ablation}
\end{table}

\section{Conclusion}
We presented a practical, high-speed framework for style-agnostic cinematic action recognition and shot retrieval. By combining TransNet V2 shot segmentation at inference with a lightweight backbone trained on CineStyle-4M—a 4-million-clip dataset spanning 31 diverse visual styles generated from MovieNet and Kinetics-400 via TeleStyle V2—our approach eliminates domain-specific appearance bias. Structurally upgrading TFC blocks with Style Normalization (SN-TFC) and optimizing an InfoNCE contrastive loss for style-agnostic action aggregation achieves strong generalization across unseen artistic mediums while preserving real-time shot classification throughput.

\bibliography{iclr2024_conference}
\bibliographystyle{iclr2024_conference}

\end{document}